\documentclass[acmsmall,screen,nonacm]{acmart}

\usepackage{amsmath}
\usepackage{graphicx}
\usepackage{textcomp}
\usepackage{xcolor}
\usepackage{booktabs}
\usepackage{multirow}
\usepackage{tikz}
\usepackage{todonotes}
\usepackage[caption=false,font=footnotesize]{subfig}
\usetikzlibrary{positioning,arrows.meta,fit,backgrounds}
\usepackage{pgfplots}
\pgfplotsset{compat=1.16}
\usepgfplotslibrary{groupplots}

\newcommand{\vone}{KANRoute-v1}
\newcommand{\vtwo}{KANRoute-v2}

\begin{document}

\title[KANRoute]{KANRoute: Learned Adaptive Expert Routing\\for Energy-Efficient Mixture-of-Experts Language Models}

\author{Walaa Amer}
\affiliation{%
  \institution{Center for Embedded \& Cyber-Physical Systems, University of California, Irvine}
  \city{Irvine}
  \state{California}
  \country{USA}}
\orcid{0009-0002-1753-6170}
\email{walaaa@uci.edu}

\author{Fadi Kurdahi}
\affiliation{%
  \institution{Center for Embedded \& Cyber-Physical Systems, University of California, Irvine}
  \city{Irvine}
  \state{California}
  \country{USA}}
\orcid{0000-0002-6982-365X}
\email{kurdahi@uci.edu}

\begin{abstract}
Mixture-of-Experts language models run a fixed number of experts for every token, although many tokens need fewer. We present KANRoute, a retrofit that adds a small Kolmogorov-Arnold Network layer to the frozen router of a pretrained model. The layer learns a correction to the router scores so that top-p routing stops earlier on easy tokens, while the selected experts keep their original weights and a single threshold sets the quality and computation trade-off at inference time. On Qwen3-30B-A3B, interpolated to a matched five percent perplexity increase, KANRoute runs 6.15 of 8 experts per token, against 7.24 for the best training-free baseline, and it saves the most decoding energy of all methods tested. On an NVIDIA Jetson AGX Orin embedded platform, at about a two percent perplexity increase, it saves 12.0\% and 11.3\% of the energy per token on Qwen1.5-MoE-A2.7B and OLMoE-1B-7B at batch size 1, and 23.1\% and 13.4\% at batch size 8, more than every baseline. On an NVIDIA A100 GPU, it removes up to 23\%, 36\% and 50\% of the experts on Qwen3-30B-A3B, Gemma-4-26B-A4B and ERNIE-4.5-21B-A3B at a five percent perplexity increase, and saves up to 13.6\%, 19.6\% and 32.0\% of the decoding energy per token.
\end{abstract}



\maketitle

\section{Introduction}
Mixture-of-Experts (MoE) language models reach the quality of large dense models while running only a fraction of their parameters for each token~\cite{shazeer2017,fedus2022switch}. Every MoE layer holds many small feed-forward networks, called experts, and a lightweight router that chooses which of them process each token. In widely used open models the router always selects a fixed number of experts per token, the $k$ highest-scoring ones (top-$k$ routing). Qwen1.5-MoE-A2.7B~\cite{qwen15moe}, for example, runs 4 of its 60 routed experts for every token, and Qwen3-30B-A3B~\cite{qwen3} runs 8 of 128.

\begin{figure}[t]
\centering
\subfloat[GPU energy per decoded token versus the number of experts per token\label{fig1}]{%
  \includegraphics[width=0.48\textwidth]{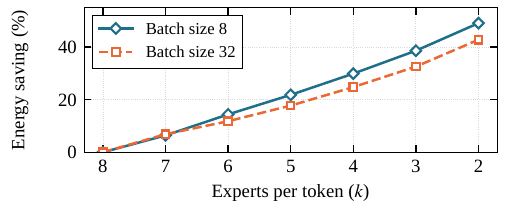}}\hfill
\subfloat[Top-$p$ stopping on the native router probabilities\label{fig3}]{%
  \includegraphics[width=0.48\textwidth]{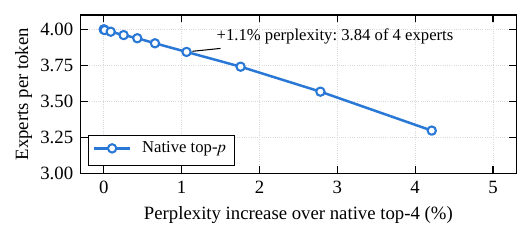}}
\caption{Motivation for adaptive expert routing. (a) Energy per token falls steadily as fewer experts run. (b) The native router's probabilities are a poor stopping signal for top-$p$ routing, so it keeps nearly all experts.}
\label{fig:motivation}
\end{figure}

A fixed number of experts is wasteful. Some tokens are easy to predict and can depend mostly on one or two experts, while others benefit from all $k$. Because inference cost and energy grow with the number of experts that run, an allocation that adapts to each token can reduce computation without a matching loss in quality. 
Figure~\ref{fig1} shows that, when running inference with Qwen3-30B-A3B at batch size~8 on an NVIDIA A100 GPU, each routed expert removed per token saves about 7\% to 8\% of the decoding energy per token: running 4 instead of 8 experts saves 29.9\%, and running 2 saves 49.1\%. These savings matter most on embedded platforms, whose power and thermal budgets are tight. Existing training-free methods adapt the allocation by thresholding the router's own probabilities, either keeping experts until their cumulative probability reaches a level $p$ (top-$p$ routing~\cite{huang2024harder}) or dropping experts whose probability is small relative to the top expert (expert skipping~\cite{lu2024notall}). Trained methods such as Ada-K~\cite{yue2025adak} learn a separate allocator that predicts how many experts each token needs.

We show that the native router probabilities are a poor stopping signal, and propose KANRoute, a small learned correction to a pretrained router's scores built from Kolmogorov-Arnold Network (KAN) layers~\cite{liu2025kan}. A KAN layer represents each output as a sum of learned one-dimensional functions of its inputs, which makes the correction both expressive and directly interpretable. The base model and its router stay frozen; only the added layer is trained, and the selected experts are still weighted by the original router probabilities. At inference time, top-$p$ routing is applied to the corrected scores, so a single threshold $p$ sets the trade-off between quality and computation without retraining. Our contributions are:
\begin{enumerate}
\item \textbf{A router retrofit for frozen MoE models.} A KAN layer reshapes the native router's scores so that top-$p$ routing stops earlier on tokens that need fewer experts, while the experts that run keep their original weights.
\item \textbf{Two architectures.} \vone{} is a dense KAN layer over all expert scores. \vtwo{} is a sparse KAN layer that combines each expert's own score with the share of probability held by the native top-$k$ experts.
\item \textbf{A controlled evaluation} against native top-$p$, native skipping and a faithful reimplementation of Ada-K, together with same-size multilayer perceptron (MLP) and linear controls, on five models from four families, Qwen3-30B-A3B, Gemma-4-26B-A4B and ERNIE-4.5-21B-A3B on a data-center GPU and Qwen1.5-MoE-A2.7B and OLMoE-1B-7B on an NVIDIA Jetson AGX Orin embedded platform, with hyperparameters transferred without retuning, covering experts per token, measured energy, decode latency and, on Qwen3, downstream accuracy.
\end{enumerate}

\section{Background and Related Work}
\subsection{Mixture-of-Experts Routing}
Sparsely gated MoE layers~\cite{shazeer2017} replace a dense feed-forward block with $E$ experts and a router. For a token with hidden state $h$, the router computes one score per expert, $s = Wh$, and a softmax turns the scores into probabilities $\pi$. Top-$k$ routing runs the $k$ most probable experts and combines their outputs, weighted by their probabilities. This scheme underlies GShard~\cite{lepikhin2021gshard}, Switch Transformer~\cite{fedus2022switch}, Mixtral~\cite{jiang2024mixtral}, DeepSeekMoE~\cite{dai2024deepseekmoe}, OLMoE~\cite{muennighoff2025olmoe} and the Qwen MoE models~\cite{qwen15moe,qwen3}. Models differ in whether the chosen weights are renormalized to sum to one and in whether shared experts run for every token. Since the cost of a token grows roughly linearly with the number of experts that run, $k$ is a direct lever on inference cost and energy.

\subsection{Adaptive Numbers of Experts}
\textit{Training-free thresholds.} Top-$p$ routing~\cite{huang2024harder} adds experts in order of probability until their cumulative probability reaches $p$; it needs no training and has one control parameter. Expert skipping~\cite{lu2024notall} drops experts whose probability is below a fraction $\beta$ of the top expert's. Both read the router's probabilities as they are. These are a poor stopping signal (Fig.~\ref{fig3}): on Qwen1.5-MoE-A2.7B, native top-$p$ still needs 3.84 of 4 experts per token to stay within 1\% of the original perplexity. The router was trained to weight a fixed set of experts, not to decide when to stop, so its probabilities do not separate a token whose last experts barely matter from one that needs them. Moreover, the top-$k$ experts hold only part of the total probability; when they hold little, top-$p$ cannot stop early even if the remaining experts contribute almost nothing. Expert skipping uses a relative criterion and performs better, but reads the same unadapted probabilities.

\textit{Learned allocation.} Ada-K~\cite{yue2025adak} is the closest prior work. It trains a separate allocator per layer, a linear map from the hidden state to a distribution over the number of experts, with proximal policy optimization (PPO)~\cite{schulman2017ppo} on the frozen model. It has no inference-time control: a different quality-computation trade-off requires retraining with a different penalty coefficient. Other approaches change the model itself, for example with null or zero-computation experts~\cite{zeng2024adamoe,jin2025moepp} or threshold-based routing trained into the model~\cite{yang2024xmoe}; they require training or fine-tuning the full model, which KANRoute avoids.

\subsection{Kolmogorov-Arnold Networks}
\label{sec:kan}
Kolmogorov-Arnold Networks (KANs)~\cite{liu2025kan} build on the Kolmogorov-Arnold representation theorem: any continuous function of $n$ variables on a bounded domain can be written using only univariate functions and addition,
\begin{equation}
f(x) = \sum_{q=1}^{2n+1} \Phi_q\Big(\sum_{p=1}^{n} \phi_{q,p}(x_p)\Big).
\label{eq:ka}
\end{equation}
A KAN layer generalizes the inner sum to arbitrary input and output widths. An MLP learns linear weights on its edges and applies a fixed nonlinearity at its nodes; a KAN instead learns a nonlinear univariate function on every edge, and each node only sums its incoming edges. For inputs $z$, output $e$ of a KAN layer is
\begin{equation}
\delta_e(z) = \sum_{j} \varphi_{e,j}(z_j), \quad \varphi(x) = w_b\,\mathrm{SiLU}(x) + w_s \sum_{i} c_i B_i(x),
\label{eq:kan}
\end{equation}
where the $B_i$ are B-spline basis functions of order $k_s$ on a grid of $G$ intervals ($G + k_s$ coefficients $c_i$ per edge), and the SiLU term~\cite{elfwing2018silu} adds a smooth global component that keeps gradients informative outside the grid. Three properties of this form matter for routing. \textit{Locality:} a cubic B-spline is nonzero on only four grid intervals, so each coefficient shapes the function near specific input values, and capacity goes where the inputs fall. \textit{Interpretability:} every edge is a one-dimensional curve that can be plotted, pruned or replaced by a simpler form. \textit{Cost:} a dense KAN layer has about $G + k_s$ times the parameters of a linear layer of the same shape, but the basis values of each input are computed once and shared by all outputs, so evaluation is a small basis expansion followed by a matrix product.

\section{Methodology}
\begin{figure*}
\centering
\includegraphics[width=\textwidth]{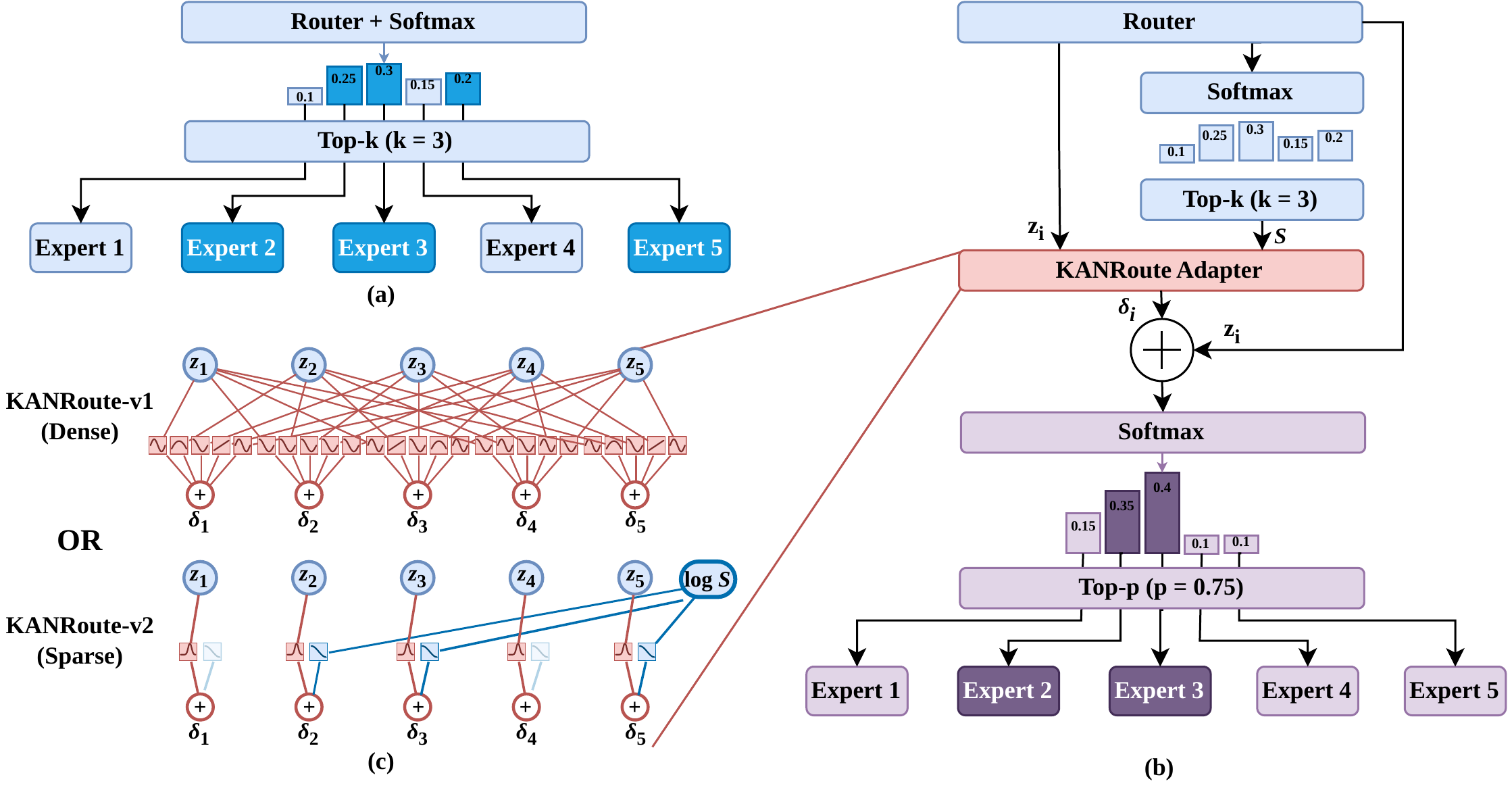}
\caption{Overview of KANRoute in one MoE layer, illustrated with five experts. (a) Native top-$k$ routing ($k=3$) always runs the three highest-scoring experts. (b) KANRoute: a KAN layer adds a learned correction to the frozen router's scores, and top-$p$ routing ($p=0.75$) on the corrected probabilities selects among the native top-$k$ candidates. Here experts~3 and~2 already reach $p$, so expert~5 is skipped and two experts run instead of three; the experts that run are still weighted by the native probabilities. (c) The two KAN layers for the correction. \vone{} is dense, with a learned curve from every standardized score $z_j$ to every correction $\delta_e$ ($E^2$ curves). \vtwo{} is sparse, with one curve of each expert's own score and one curve of the log top-$k$ share $\log S$ for the candidates ($2E$ curves).}
\label{fig2}
\end{figure*}

KANRoute adds one trained layer to each MoE layer of a frozen pretrained model (Fig.~\ref{fig2}). The native router still computes its expert scores, the KAN layer adds a learned correction to them, and top-$p$ routing on the corrected scores decides how many and which experts run. The experts that run are weighted by the native router's probabilities, so only the selection changes.

\subsection{Routing with Corrected Scores}
Let a MoE layer have $E$ routed experts, of which the original model runs the top $k$. For a token with hidden state $h$, the frozen router produces scores $s = Wh$ and native probabilities $\pi = \mathrm{softmax}(s)$. KANRoute computes a correction $\delta$ from the router scores with a KAN layer and forms the corrected scores and selection probabilities
\begin{equation}
\hat{s}_e = s_e + g\,\delta_e, \qquad q = \mathrm{softmax}(\hat{s}),
\label{eq:corr}
\end{equation}
where $g$ is one learned output gain per layer. Selection then proceeds in three steps. (i) \textit{Candidates}: only the native top-$k$ experts, ranked by $\pi$, are eligible, so a KAN router can remove experts but never add one the original model would not have run. (ii) \textit{Top-$p$}: the candidates are sorted by $q$ and kept until their cumulative probability reaches the threshold $p$, with at least one expert always kept. (iii) \textit{Mixing}: the selected experts' outputs are combined with the native probabilities $\pi$ as weights, renormalized over the selected experts for models that renormalize their chosen weights natively (Qwen3 and Gemma~4). Shared experts always run and are unchanged. Because the correction starts at zero, an untrained KANRoute router is exactly native top-$p$.

We study two KAN layers for the correction $\delta$ as shown in Figure \ref{fig2} (c). They share the routing procedure above and differ only in which inputs each expert's correction depends on. \vone{} is a dense layer that lets every expert's correction depend on the standardized scores $z$ of all experts, without assuming any structure. \vtwo{} is a sparse layer in which each expert's correction depends only on its own score and on the share of probability held by the native top-$k$ experts, the quantity that decides how early top-$p$ can stop.

\subsubsection{\vone}
\vone{} is a dense $E \times E$ KAN layer: every expert's correction is a sum of functions of all $E$ standardized scores, with no hand-designed features. It makes no assumption about which inputs matter, but this generality has two costs. First, it has $E^2$ edges per layer, so its size grows quadratically with the number of experts (7.86M parameters on Qwen3-30B-A3B). Second, it cannot compute the quantity that most directly limits top-$p$: the top-$k$ share $S$, the total native probability of the top-$k$ experts. Each output of a KAN layer is a sum of one-input functions, whereas $S$ is a ratio of sums over a set of experts that changes with every token, so \vone{} can only approximate it through its many cross-expert edges.

\subsubsection{\vtwo}
\vtwo{} removes both costs by giving each expert only the two inputs that top-$p$ stopping depends on. Top-$p$ compares the candidates' cumulative selection probability with $p$, but the candidates can accumulate at most their combined probability: when the share $S$ is below $p$, top-$p$ keeps all $k$ experts, however little the last ones contribute. Adding the same term $c$ to every candidate's score leaves their order unchanged and multiplies their combined odds $S/(1-S)$ by $e^{c}$, so a term that depends on $S$ sets how early top-$p$ can stop for each token. Each expert's own score, in turn, sets the order and spacing of the candidates, and so how quickly they accumulate probability. \vtwo{} therefore keeps one curve of each expert's own score and replaces all cross-expert edges with one curve of the log share:
\begin{equation}
\delta_e =
\begin{cases}
\varphi_e(z_e) + \psi_e(\log S), & \text{if } e \in \text{top-}k,\\
\varphi_e(z_e), & \text{otherwise}.
\end{cases}
\label{eq:v2}
\end{equation}

The share term acts only on the top-$k$ experts, because a shift applied to all experts would cancel in the softmax. We give the share to the layer as $\log S$ for three reasons. First, both inputs are then on the same scale: the router scores are log-probabilities up to a constant per token, since $s_e = \log \pi_e + \mathrm{LSE}(s)$, where $\mathrm{LSE}(x) = \log \sum_i e^{x_i}$ is the log-sum-exp of a set of scores, and $\log S$ is the log of a probability. Second, an additive correction to the scores changes probabilities multiplicatively, so moving $S$ from 0.1 to 0.2 matters as much as moving it from 0.4 to 0.8; the log gives each doubling the same width on the spline grid, whereas the raw share would compress the low values, which belong to the tokens furthest from reaching $p$. Third, the $k$ most probable experts hold at least $k/E$ of the probability, so $\log S$ always lies between $\log(k/E)$ and 0, a fixed range that suits a spline grid. It is also cheap to compute: $\log S = \mathrm{LSE}(s_{\text{top-}k}) - \mathrm{LSE}(s)$, where $s_{\text{top-}k}$ are the scores of the native top-$k$ experts, is a difference of two log-sum-exp reductions over the scores, so it needs no extra softmax. \vtwo{} has $2E$ edges per layer, linear in the number of experts: 123,072 parameters on Qwen3-30B-A3B, 64 times fewer than \vone.

Both KAN layers are of the form~\eqref{eq:kan} with cubic splines ($k_s = 3$) on $G = 5$ grid intervals, i.e., 8 basis functions and 10 parameters per edge. Their inputs $z$ are the router scores standardized per expert, with mean and standard deviation fixed on one calibration batch and scaled so that 95\% of values fall inside the spline grid $[-1,1]$. All edges are initialized to zero.

\subsection{Training Objective}
\label{sec:training}
Only the added layers are trained, with a loss that trades quality against computation:
\begin{equation}
\mathcal{L} = \mathrm{KL}\big(P_{\text{native}} \,\|\, P_{\text{routed}}\big) + \lambda\, \mathbb{E}[n_{\text{experts}}],
\label{eq:loss}
\end{equation}
where $P_{\text{native}}$ and $P_{\text{routed}}$ are the next-token distributions of the original model and of the model with KANRoute selection, and $\lambda$ is the price of one expert per token in every layer, in nats of divergence. Since hard top-$p$ selection is not differentiable, the expert at rank $r$ is included with weight $\sigma\big((p - C_r)/\tau\big)$, where $C_r$ is the cumulative selection probability of the experts ranked before it. The temperature $\tau$ sets how sharp this relaxation is: candidates well inside or beyond the threshold receive weights close to 1 or 0, as in hard top-$p$, and only those within a few $\tau$ of $p$, whose selection a small change in the scores could flip, receive fractional weights and carry the gradient. As $\tau \rightarrow 0$ the relaxation becomes hard top-$p$, which is used at inference.

The threshold $p$ used in training determines which operating point the router learns, so the quality-matched schedule trains at perplexity budgets: each step targets a perplexity increase $t$ between +1\% and +5\%, i.e., a divergence budget $\varepsilon = \ln(1+t)$, and each router keeps one threshold per budget that is updated after every step by stochastic root-finding, $\mathrm{logit}(p) \leftarrow \mathrm{logit}(p) + 0.05\,(\mathrm{KL} - \varepsilon)/\varepsilon$. A small fraction of steps (15\%) uses a uniformly drawn $p$ so that all thresholds remain trained.

The KL divergence to the native model is the expected increase in log-perplexity when the targets are the native model's own predictions. We use it instead of the cross-entropy on the training tokens because it needs no labels and has lower variance than the loss on individual tokens. It only steers training: every threshold we report is recalibrated on the measured perplexity of the validation split. The two controls in training play different roles: the root-finding sets $p$ so that each step meets its quality budget, and at that fixed quality $\lambda$ prices the experts that run, so the router learns to meet the budget with fewer of them.

\section{Evaluation}
\subsection{Experimental Setup}
\textit{Models and platforms.} On one NVIDIA A100 80\,GB GPU, we evaluate three recent models from different families in bfloat16: Qwen3-30B-A3B-Base~\cite{qwen3} (48 MoE layers) and Gemma-4-26B-A4B~\cite{gemma4} (30 MoE layers), which both route 8 of 128 experts per token, and ERNIE-4.5-21B-A3B~\cite{ernie45} (27 MoE layers), which routes 6 of 64 experts with a learned selection bias. On an NVIDIA Jetson AGX Orin 64\,GB embedded platform, we evaluate two smaller models in bfloat16: Qwen1.5-MoE-A2.7B~\cite{qwen15moe} (60 routed experts, 4 per token, plus 4 always-on shared experts) and OLMoE-1B-7B~\cite{muennighoff2025olmoe} (64 experts, 8 per token). All results are measured with our PyTorch implementation of each model, in which the router and selection step of every method, native top-$k$ included, are compiled with CUDA-graph replay; on the Jetson, whose PyTorch has no torch.compile backend, they are captured once as a CUDA graph and replayed at every decode step. All pretrained weights are frozen, and our routing implementation reproduces every original model with native top-$k$ selection.

\textit{Training.} All learned routers, including those deployed on the Jetson, are trained on the A100 on the same 4 million FineWeb-Edu~\cite{penedo2024fineweb} tokens with AdamW~\cite{loshchilov2019adamw} (learning rate $3 \times 10^{-3}$, cosine decay) and a single seed, with the same hyperparameters for every model and no per-model retuning. We set $\lambda = 0.03$, which values one expert per token at about a 3\% perplexity increase: a much lower price would make computation nearly free and leave the router little reason to depart from native top-$p$, and a much higher one would accept larger quality losses than any budget allows. Because the price and the budgets are both per-token divergences from the original model, $\lambda$ is held fixed across models. We set $\tau = 0.02$, so that the fractional zone spans about $\pm 0.04$ of probability around $p$, roughly the probability one candidate holds near the threshold: narrow enough that at most about one candidate per token is partly included, so training behaves like hard top-$p$, and wide enough that the boundary candidate of many tokens falls inside it and sends gradient to the router.

\textit{Baselines.} We compare with native top-$k$, \textit{native top-$p$}~\cite{huang2024harder} and \textit{native skipping}~\cite{lu2024notall} with calibrated thresholds, and \textit{Ada-K}~\cite{yue2025adak}, reimplemented as described in its paper and trained on the same data; Ada-K has no inference-time control and is evaluated at the single point it reaches.

\textit{Protocol.} Quality is the perplexity increase over native top-$k$ on WikiText-103~\cite{merity2017wikitext}. Each method's control parameter is calibrated by bisection on 49,152 tokens of the validation split to targets of +1\% to +5\%, and test perplexity is measured on 200,000 tokens of the test split. On the A100, experts per token are compared at matched test perplexity, interpolated from each method's sweep; the Jetson results, energy, latency and accuracy are reported at the calibrated settings themselves, which reach slightly different test perplexities. Energy per decoded token is relative to native top-$k$ measured in the same session. On the A100, it is the GPU energy read from the NVIDIA Management Library (NVML) energy counter, without host energy, at batch sizes 8 and 32; passes during which another process used the GPU are discarded. Qwen3 uses one repeat over 16 and 32 windows of 1,024 tokens, and Gemma~4 and ERNIE-4.5 use three repeats over 8 and 32 windows of 512 tokens, in a different random order each, whose values differ by 0.56\% and 1.60\% at the median. On the Jetson, it is the energy of the GPU-and-SoC rail (VDD\_GPU\_SOC) of the board's INA3221 power monitors, sampled every 5\,ms and integrated over one decoding pass of 8 $\times$ 1,024 tokens at batch size 1 and 16 $\times$ 1,024 tokens at batch size 8, with all methods measured in one session; summing all four monitored rails changes each saving by at most 1.3 points and changes the order of the methods only where two are within 0.2 points. The Jetson runs in its MAXN power mode with clocks fixed by \texttt{jetson\_clocks}, so dynamic frequency scaling does not vary between methods. Idle power is not subtracted, so every saving is relative to the total energy drawn on the rail, which understates the relative saving of the work itself. Energy and latency are measured during token-by-token decoding with a key-value cache, the phase KANRoute targets: each decode step processes one token per sequence, whereas during prefill a long prompt activates nearly every expert in each layer. Accuracy on Qwen3 covers six zero-shot tasks~\cite{clark2018arc,zellers2019hellaswag,bisk2020piqa,sakaguchi2020winogrande,clark2019boolq}, 5-shot MMLU~\cite{hendrycks2021mmlu} and 5-shot GSM8K~\cite{cobbe2021gsm8k}. All routers are therefore evaluated outside their training domain: they are trained on FineWeb-Edu and evaluated on WikiText-103 perplexity, zero-shot reasoning, knowledge and mathematics.

\subsection{Results}
\begin{table}[t]
\caption{Results on the A100. (a) Experts per token at matched test perplexity, interpolated from each method's sweep (native top-$k$ runs 8 on Qwen3 and Gemma~4 and 6 on ERNIE-4.5). (b) Energy saved per token (\%) relative to native top-$k$ at batch size 8 / 32, at each validation-calibrated setting.}
\label{tab:a100}
\centering
\footnotesize
\setlength{\tabcolsep}{3pt}
\begin{tabular*}{\textwidth}{@{\extracolsep{\fill}}llccccc@{}}
\toprule
Model & Method & +1\% & +2\% & +3\% & +4\% & +5\% \\
\midrule
\multicolumn{7}{@{}l}{\textit{(a) Experts per token} $\downarrow$} \\
\midrule
\multirow{4}{*}{Qwen3} & Native top-$p$ & 7.89 & 7.79 & 7.69 & 7.60 & 7.51 \\
 & Native skipping & 7.82 & 7.67 & 7.52 & 7.38 & 7.24 \\
 & \vone & 7.55 & 7.19 & 6.91 & 6.70 & 6.50 \\
 & \vtwo & \textbf{7.22} & \textbf{6.81} & \textbf{6.57} & \textbf{6.36} & \textbf{6.15} \\
\midrule
\multirow{4}{*}{Gemma~4} & Native top-$p$ & 7.57 & 7.26 & 6.99 & 6.74 & 6.50 \\
 & Native skipping & 7.00 & 6.49 & 6.10 & 5.84 & 5.59 \\
 & \vone & 6.99 & 6.51 & 6.23 & 5.98 & 5.74 \\
 & \vtwo & \textbf{6.69} & \textbf{6.19} & \textbf{5.70} & \textbf{5.31} & \textbf{5.13} \\
\midrule
\multirow{4}{*}{ERNIE-4.5} & Native top-$p$ & 5.79 & 5.62 & 5.46 & 5.31 & 5.15 \\
 & Native skipping & 5.24 & 4.64 & 4.23 & 3.96 & 3.72 \\
 & \vone & 4.38 & 4.03 & 3.83 & 3.65 & 3.52 \\
 & \vtwo & \textbf{3.91} & \textbf{3.63} & \textbf{3.36} & \textbf{3.10} & \textbf{2.97} \\
\midrule
\multicolumn{7}{@{}l}{\textit{(b) Energy saved per token (\%), batch size 8 / 32} $\uparrow$} \\
\midrule
\multirow{4}{*}{Qwen3} & Native top-$p$ & 0.2 / 1.3 & 1.9 / 2.0 & 2.3 / 2.0 & 3.1 / 0.3 & 4.0 / 1.9 \\
 & Native skipping & 1.7 / 1.5 & 3.1 / 2.5 & 4.1 / 3.0 & 5.2 / 4.5 & 6.5 / 3.7 \\
 & \vone & 3.8 / 1.5 & 5.6 / 4.4 & 7.5 / 5.8 & 9.0 / 6.4 & 10.1 / 7.6 \\
 & \vtwo & \textbf{5.3} / \textbf{4.6} & \textbf{8.0} / \textbf{6.7} & \textbf{9.4} / \textbf{7.9} & \textbf{11.8} / \textbf{8.2} & \textbf{13.6} / \textbf{11.1} \\
\midrule
\multirow{4}{*}{Gemma~4} & Native top-$p$ & 3.2 / 1.9 & 4.1 / 3.2 & 5.6 / 4.3 & 7.9 / 6.4 & 9.3 / 7.5 \\
 & Native skipping & 7.8 / \textbf{5.9} & 9.2 / 7.6 & 12.4 / 10.0 & 14.3 / 12.2 & 16.1 / 13.4 \\
 & \vone & 5.2 / 2.6 & 8.4 / 4.0 & 10.4 / 6.8 & 12.7 / 8.2 & 14.5 / 8.8 \\
 & \vtwo & \textbf{8.5} / 5.5 & \textbf{13.3} / \textbf{9.0} & \textbf{15.0} / \textbf{11.7} & \textbf{18.3} / \textbf{13.5} & \textbf{19.6} / \textbf{15.0} \\
\midrule
\multirow{4}{*}{ERNIE-4.5} & Native top-$p$ & 0.8 / 0.2 & 4.8 / 2.9 & 8.1 / 4.0 & 11.5 / 5.4 & 11.1 / 7.0 \\
 & Native skipping & 13.1 / 7.4 & 19.4 / 11.8 & 21.8 / 13.3 & 26.1 / 16.2 & 28.1 / 17.9 \\
 & \vone & 19.3 / 12.6 & 22.9 / 14.9 & 25.0 / 17.6 & 25.4 / 17.9 & 26.6 / 18.5 \\
 & \vtwo & \textbf{23.7} / \textbf{15.7} & \textbf{26.7} / \textbf{18.8} & \textbf{29.8} / \textbf{22.2} & \textbf{30.7} / \textbf{22.3} & \textbf{32.0} / \textbf{23.7} \\
\bottomrule
\end{tabular*}
\end{table}

\subsubsection{Expert and Energy Savings}
\begin{figure*}[t]
\centering
\includegraphics[width=\textwidth]{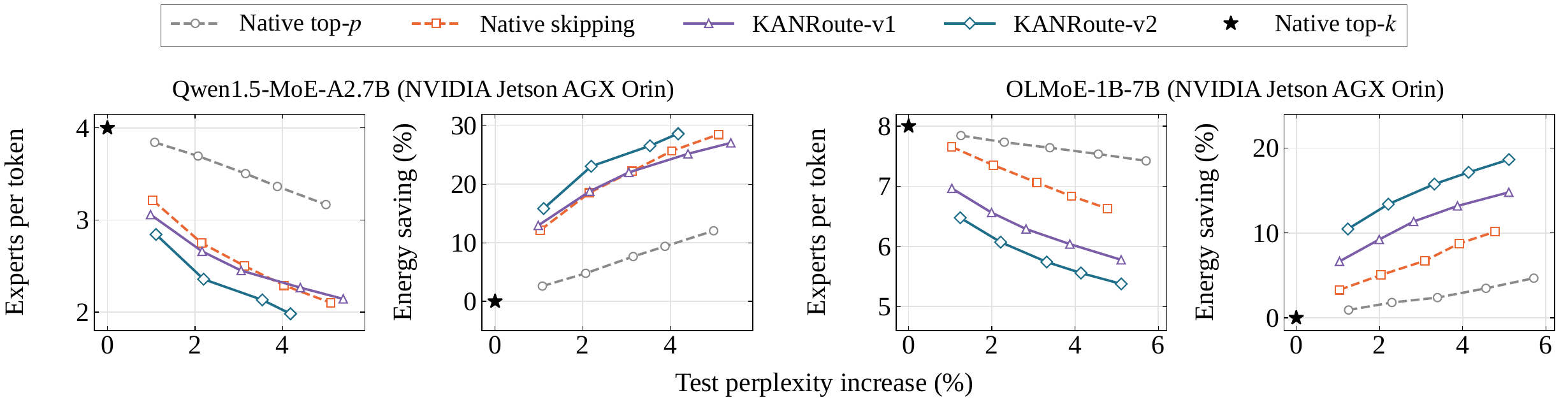}
\caption{Results on the Jetson AGX Orin for Qwen1.5-MoE-A2.7B and OLMoE-1B-7B: experts per token and energy saved per token, against the test perplexity increase each setting reached. Each point is one validation-calibrated setting (+1\% to +5\%); energy is relative to native top-$k$ measured in the same session. On Qwen1.5-MoE, the calibration of \vtwo{} selected the same threshold for +4\% and +5\%.}
\label{fig:jetson}
\end{figure*}

\vtwo{} runs the fewest experts of all methods at every quality budget on all five models (Table~\ref{tab:a100}(a) and Fig.~\ref{fig:jetson}). On Qwen3, it removes 10\% of the experts for a 1\% perplexity increase and 23\% for a 5\% increase (6.15 of 8 experts per token), while native skipping removes under 10\% even at a 5\% increase: \vtwo{} needs 8\% to 15\% fewer experts than native skipping and up to 18\% fewer than native top-$p$. On Gemma~4, \vtwo{} removes up to 36\% of the experts (5.13 of 8 at +5\%), 4\% to 9\% fewer than native skipping and 12\% to 21\% fewer than native top-$p$. On ERNIE-4.5, which routes 6 of 64 experts, the gains are largest: \vtwo{} removes 35\% of the experts for a 1\% perplexity increase and half of them for a 5\% increase (2.97 of 6 experts per token), 20\% to 25\% fewer than native skipping and 32\% to 42\% fewer than native top-$p$. These gains come from a small router (123k parameters on Qwen3, under 0.001\% of the base model) and hold on four model families with hyperparameters transferred without any retuning. Ada-K has no inference-time control and reaches a single operating point on each model, outside the +1\% to +5\% budgets on the A100 models, so we compare it with \vtwo{} recalibrated to the same validation perplexity (Table~\ref{tab:adak}). On all five models, \vtwo{} runs fewer experts than Ada-K. On Qwen3, it runs 5.20 experts against Ada-K's 5.63, at a slightly higher test perplexity (+13.2\% against +12.8\%); interpolated to Ada-K's exact test perplexity, it still needs 0.37 fewer (5.26). On ERNIE-4.5, it runs fewer experts at a lower perplexity. On Gemma~4, both methods lose more than 20\% perplexity, so this comparison is only indicative.

These expert savings translate directly into energy savings (Table~\ref{tab:a100}(b)). On Qwen3, \vtwo{} saves the most energy at every budget, up to 13.6\% per token at batch size 8, about twice the saving of native skipping (6.5\%). On Gemma~4, from +2\% upward it saves 13.3\% to 19.6\% at batch size 8, the most of all methods and up to 4.1 points more than native skipping. On ERNIE-4.5, it saves the most energy at every budget, 23.7\% to 32.0\% at batch size 8. At batch size 32 the savings are smaller, because a larger batch activates more distinct experts in each step, but \vtwo{} still saves the most on Qwen3 and ERNIE-4.5 at every budget, and on Gemma~4 from +2\% upward. Energy falls by about 0.6\% for every 1\% fewer experts, the same rate as when a fixed number of experts is forced (Fig.~\ref{fig1}). At Ada-K's operating point, \vtwo{} saves more energy than Ada-K on every model and batch size except ERNIE-4.5 at batch size 8, where the two are level (Table~\ref{tab:adak}).

\textit{Edge deployment.} On the Jetson AGX Orin, \vtwo{} again runs the fewest experts at every quality budget on both models and saves the most energy at batch size 8 (Fig.~\ref{fig:jetson}). At the +2\% setting, it runs 2.36 of 4 routed experts on Qwen1.5-MoE and 6.07 of 8 on OLMoE, and saves 23.1\% and 13.4\% of the energy per token at batch size 8, against 18.8\% and 9.2\% for \vone{} and 18.5\% and 5.0\% for native skipping. Batch size 8 corresponds to an edge device serving several concurrent requests or sensor streams, as on a robot or a vehicle. At batch size 1, the typical single-user setting, each dropped expert saves less, because fixed per-token work, such as attention, embeddings and kernel launches, is a larger share of each step (Fig.~\ref{fig:jetson}). At the +2\% setting, \vtwo{} still saves the most: 12.0\% on Qwen1.5-MoE and 11.3\% on OLMoE. On OLMoE it saves the most at every budget and both batch sizes; on Qwen1.5-MoE the methods are closer at batch size 1, and native skipping matches \vtwo{} at +4\% and saves more at +5\%, where the calibration of \vtwo{} repeats its +4\% setting. Native top-$p$ barely helps on OLMoE, because its router spreads probability over many of its 64 experts, so a probability threshold rarely stops before the eighth expert. The router also pays for itself in time (Table~\ref{tab:decode}): at the +2\% setting, \vtwo{} shortens the decode step by 13\% and 26\% on Qwen1.5-MoE at batch sizes 1 and 8, and by 11\% and 14\% on OLMoE, while its router adds only 0.2\% to 0.9\% of a native step. Against Ada-K, \vtwo{} runs fewer experts and saves more energy on both Jetson models (Table~\ref{tab:adak}); on OLMoE, Ada-K's policy lowers the average to only 7.78 experts.

\textit{Memory footprint.} Adaptive routing reduces the computation and energy per token, not the memory footprint: all experts stay resident, which the Orin's 64\,GB of unified memory allows for both models. On modules with less memory, experts must be offloaded or cached, and every expert a token skips is one fewer expert to fetch. At batch size 1, the experts fetched in each step are exactly those the token selects, so the reduction in experts per token at the +2\% setting, 41\% on Qwen1.5-MoE and 24\% on OLMoE, translates directly into fewer transfers.

\begin{table}[t]
\caption{Comparison with Ada-K at its single operating point. \vtwo{} is calibrated to the validation perplexity Ada-K reaches; experts per token and perplexity increase are measured on the test split, and energy saved per token is relative to native top-$k$, at batch sizes 8 and 32 on the A100 and 8 and 1 on the Jetson.}
\label{tab:adak}
\centering
\footnotesize
\begin{tabular*}{\textwidth}{@{\extracolsep{\fill}}llcccc@{}}
\toprule
 & & \multicolumn{2}{c}{Experts (test ppl.\ increase)} & \multicolumn{2}{c}{Energy saved (\%)} \\
\cmidrule(lr){3-4}\cmidrule(lr){5-6}
Platform & Model & Ada-K~\cite{yue2025adak} & \vtwo & Ada-K & \vtwo \\
\midrule
\multirow{3}{*}{A100} & Qwen3-30B-A3B & 5.63 (+12.8\%) & \textbf{5.20} (+13.2\%) & 15.5 / 8.3$^{\mathrm{a}}$ & \textbf{19.4} / \textbf{14.8} \\
 & Gemma-4-26B-A4B & 3.54 (+23.8\%) & \textbf{3.05} (+26.4\%) & 31.1 / 26.2 & \textbf{34.0} / \textbf{29.5} \\
 & ERNIE-4.5-21B-A3B & 2.80 (+8.5\%) & \textbf{2.66} (+7.9\%) & 34.2 / 24.0 & 34.1 / \textbf{26.6} \\
\midrule
\multirow{2}{*}{Jetson} & Qwen1.5-MoE-A2.7B & 2.22 (+4.7\%) & \textbf{1.98} (+4.2\%) & 25.8 / 14.5 & \textbf{28.7} / \textbf{14.9} \\
 & OLMoE-1B-7B & 7.78 (+6.3\%) & \textbf{5.20} (+6.2\%) & 2.1 / 1.1 & \textbf{20.2} / \textbf{16.9} \\
\bottomrule
\end{tabular*}
\par\smallskip
{\footnotesize $^{\mathrm{a}}$Re-measured in a separate session, relative to native top-8 measured in that session.}
\end{table}

\subsubsection{Latency Overhead}
KANRoute adds work to every MoE layer: the top-$k$ share, the learned correction and a second selection step. To isolate this cost, we time one routing call (gate, correction and selection) for a single MoE layer of Qwen3-30B-A3B on the A100, compiled as in the energy measurements and averaged over 60,000 calls on real hidden states from WikiText-103. Table~\ref{tab:overhead} shows that, compared with native top-8, \vtwo{} adds 23, 16 and 20\,$\mu$s per layer at batch sizes 1, 8 and 32. Over the 48 MoE layers, this is 1.10, 0.77 and 0.96\,ms, or 0.9\%, 0.3\% and 0.2\% of a native decode step (Table~\ref{tab:decode}). The experts \vtwo{} removes save far more than this: at the +2\% setting, it shortens the measured decode step by 5\% at batch size 1 (from 121 to 115\,ms), 9\% at batch size 8 (from 298 to 272\,ms) and 8\% at batch size 32 (from 513 to 473\,ms), with the router's overhead included. Table~\ref{tab:decode} also gives the decode times on the Jetson, discussed with the edge results. The added time hardly depends on batch size or on the number of parameters: \vtwo{} has 64 times fewer parameters than \vone{} but takes a few microseconds longer, because its top-$k$ and log-sum-exp steps add GPU operations. At these sizes the cost is set by launching GPU work rather than by arithmetic.

\begin{table}[t]
\caption{Decode step time in ms, measured end to end with the router overhead included, for native top-$k$ and for \vtwo{} at the +2\% setting; in parentheses, the change from native top-$k$. The last column is the time \vtwo{}'s router adds over all MoE layers, as a share of the native step. A100 batch size 1: mean of three repeats in a separate session.}
\label{tab:decode}
\footnotesize
\centering
\begin{tabular*}{\textwidth}{@{\extracolsep{\fill}}llcccc@{}}
\toprule
Platform & Model & Batch & Native top-$k$ & \vtwo{} at +2\% & \vtwo{} router \\
\midrule
\multirow{3}{*}{A100} & \multirow{3}{*}{Qwen3-30B-A3B} & 1 & 121 & \textbf{115} ($-$5\%) & 1.10 (0.9\%) \\
 & & 8 & 298 & \textbf{272} ($-$9\%) & 0.77 (0.3\%) \\
 & & 32 & 513 & \textbf{473} ($-$8\%) & 0.96 (0.2\%) \\
\midrule
\multirow{4}{*}{Jetson AGX Orin} & \multirow{2}{*}{Qwen1.5-MoE-A2.7B} & 1 & 143 & \textbf{125} ($-$13\%) & 1.33 (0.9\%) \\
 & & 8 & 409 & \textbf{304} ($-$26\%) & 1.30 (0.3\%) \\
\cmidrule(l){2-6}
 & \multirow{2}{*}{OLMoE-1B-7B} & 1 & 127 & \textbf{113} ($-$11\%) & 0.63 (0.5\%) \\
 & & 8 & 380 & \textbf{325} ($-$14\%) & 0.68 (0.2\%) \\
\bottomrule
\end{tabular*}
\end{table}

\begin{table}[t]
\caption{Time of one routing call (gate, correction and selection) for one MoE layer of Qwen3-30B-A3B on an A100, in $\mu$s; in parentheses, the time added over native top-8.}
\label{tab:overhead}
\footnotesize
\centering
\begin{tabular*}{\textwidth}{@{\extracolsep{\fill}}lccc@{}}
\toprule
Method & Batch 1 & Batch 8 & Batch 32 \\
\midrule
Native top-8 & 172 & 175 & 174 \\
Native top-$p$ & 176 & 175 & 176 \\
Native skipping & 176 & 176 & 176 \\
Ada-K~\cite{yue2025adak} & 184 & 184 & 182 \\
\vone & 188 & 190 & 188 \\
\vtwo & 195 (+23) & 191 (+16) & 194 (+20) \\
\bottomrule
\end{tabular*}
\end{table}

Three design choices keep the overhead small. First, KANRoute reads only the scores the frozen gate already computes, so it adds no matrix product over the hidden dimension, the main cost of a learned router; \vtwo{} adds 2,564 parameters per layer on Qwen3, 1.0\% of the gate. Second, \vtwo{} has only two one-input curves per expert, its share curve is applied only to the $k$ candidates, and $\log S$ is the difference of two log-sum-exp reductions over the scores, so it needs no extra softmax. Third, the router and selection step are compiled with CUDA-graph replay, and every method, native top-$k$ included, runs through the same compiled path. Because the router's cost is nearly independent of batch size, its share of a decode step falls as the batch grows.

\subsubsection{Downstream Accuracy}
Table~\ref{tab:acc} reports accuracy on Qwen3 at the +2\% and +5\% settings and at Ada-K's operating point. MMLU uses 30 questions per subject (1,710 questions, standard error about 0.9 points) and GSM8K the first 250 problems (standard error about 2 points). At +2\%, \vtwo{} gives the best trade-off: it runs 1.26 fewer experts than native top-8 and about 0.9 fewer than native skipping, with the same zero-shot mean as native top-$p$ (73.26 against 73.25) and an MMLU loss of 0.7 points, within one standard error of native skipping. \vone{} has a clear MMLU cost, 1.8 points at +2\% and 3.4 points at +5\%; perplexity matching alone does not guarantee matched knowledge-intensive accuracy. At +5\%, \vtwo{} loses less MMLU than \vone{} while running fewer experts, but has the lowest zero-shot mean. With the strict answer format, the learned routers are no worse than native skipping on GSM8K, which loses the most (10.0 points at +5\%). Native top-$p$ keeps more GSM8K accuracy at +5\% (90.4 / 92.4), but it runs 1.55 more experts per token than \vtwo{} (7.43 against 5.88). The +5\% comparison is unfavorable to the KANRoute routers, whose settings reached +6.8\% test perplexity against +5.6\% to +5.9\% for the baselines.

At Ada-K's operating point, where every method runs far fewer experts, the differences widen. \vtwo{} runs the fewest experts (5.20, 1.24 fewer than native skipping) and still matches native skipping on MMLU (80.00 against 79.77), at the cost of a lower zero-shot mean and the lowest ARC-Challenge accuracy, tied with Ada-K (50.0). The MMLU loss of \vone{} grows to 6.4 points, the largest in the table, continuing its pattern at +2\% and +5\%. On GSM8K, native skipping degrades most among the training-free methods (74.0 strict), while \vone{} keeps 81.6 and \vtwo{} has the best flexible-format score of the learned methods (84.4). Native top-$p$ retains the most accuracy, but it also prunes least, running 6.90 experts at the smallest perplexity increase. Ada-K has the lowest zero-shot mean of all methods. Ada-K and \vone{} run the same number of experts at nearly the same perplexity, the most direct comparison between a learned allocator and a learned score correction: \vone{} is better on the zero-shot tasks (2.6 points) and on strict-format GSM8K (13.2 points), while Ada-K is better on MMLU (4.2 points). \vtwo{} runs fewer experts than Ada-K, matches it on MMLU within one standard error, and is better on the zero-shot mean and GSM8K (Table~\ref{tab:acc}). As at +5\%, the KANRoute settings overshoot the target more on the test split (+12.7\% and +13.2\%, against +11.7\% to +12.8\% for the other methods).

\begin{table}[t]
\caption{Downstream accuracy (\%) on Qwen3-30B-A3B at the +2\%, +5\% and +10.42\% validation-calibrated settings; +10.42\% is Ada-K's operating point, which Ada-K reaches by training rather than calibration. Experts and perplexity increase (\%) are measured on the test split. The zero-shot mean covers ARC-Easy, ARC-Challenge, HellaSwag, PIQA, WinoGrande and BoolQ. GSM8K is scored with strict answer extraction, which requires the few-shot answer format (s), and with flexible extraction of the last number in the response (f).}
\label{tab:acc}
\footnotesize
\centering
\begin{tabular*}{\textwidth}{@{\extracolsep{\fill}}llcccccc@{}}
\toprule
 & Method & Experts & Ppl & 0-shot & ARC-C & MMLU & GSM8K s / f \\
\midrule
 & Native top-8 & 8.00 & -- & 73.49 & 57.4 & 83.04 & 92.4 / 93.2 \\
\midrule
\multirow{4}{*}{\rotatebox{90}{+2\%}} & Native top-$p$ & 7.79 & +2.1 & 73.25 & 56.3 & 82.92 & 89.2 / 90.8 \\
 & Native skip. & 7.67 & +2.1 & 72.93 & 55.2 & 82.28 & 85.6 / 92.4 \\
 & \vone & 7.01 & +2.5 & 72.85 & 55.4 & 81.23 & 88.8 / 90.4 \\
 & \vtwo & \textbf{6.74} & +2.2 & 73.26 & 54.7 & 82.34 & 86.0 / 90.4 \\
\midrule
\multirow{4}{*}{\rotatebox{90}{+5\%}} & Native top-$p$ & 7.43 & +5.9 & 72.45 & 54.4 & 82.11 & 90.4 / 92.4 \\
 & Native skip. & 7.14 & +5.6 & 72.18 & 53.3 & 82.16 & 82.4 / 88.0 \\
 & \vone & 6.29 & +6.8 & 72.26 & 53.0 & 79.65 & 84.0 / 86.4 \\
 & \vtwo & \textbf{5.88} & +6.8 & 71.43 & 52.2 & 81.46 & 86.4 / 89.2 \\
\midrule
\multirow{5}{*}{\rotatebox{90}{+10.42\%}} & Native top-$p$ & 6.90 & +11.7 & 70.97 & 52.0 & 82.11 & 83.6 / 90.4 \\
 & Native skip. & 6.44 & +12.4 & 71.12 & 52.5 & 79.77 & 74.0 / 78.0 \\
 & Ada-K~\cite{yue2025adak} & 5.63 & +12.8 & 68.76 & 50.0 & 80.82 & 68.4 / 82.0 \\
 & \vone & 5.63 & +12.7 & 71.37 & 52.7 & 76.67 & 81.6 / 83.6 \\
 & \vtwo & \textbf{5.20} & +13.2 & 70.14 & 50.0 & 80.00 & 75.2 / 84.4 \\
\bottomrule
\end{tabular*}
\end{table}

\subsubsection{Ablation Study}
\label{sec:ablation}
KANRoute combines two design choices: the \textit{inputs} of the correction (all $E$ expert scores in \vone, or each expert's own score plus the top-$k$ share in \vtwo) and the \textit{function class} that maps them to the correction (KAN splines). We ablate both on Qwen3 by replacing the learned curves of each router with a same-size MLP or a linear map, keeping the inputs, zero-correction initialization, data, schedule, seed and evaluation unchanged (Table~\ref{tab:ablation}).

\textit{Function class.} The KAN is the best function class for every input structure and at every quality budget (Table~\ref{tab:ablation}). Its advantage is largest when the inputs carry no built-in structure: with all $E$ scores as inputs, \vone{} needs 0.39 to 0.62 fewer experts than an MLP with the same parameter count and 0.23 to 0.35 fewer than a linear map, and the MLP falls behind native skipping at +1\%. This is consistent with the locality of spline edges (Section~\ref{sec:kan}): each learned curve can shape the correction near the score ranges that decide whether a candidate is kept, whereas an MLP applies one fixed nonlinearity to weighted sums of all inputs. With the two inputs of \vtwo{}, the KAN still leads at every budget, by 0.10 to 0.14 experts over the MLP and 0.04 to 0.06 over the linear map, at the same parameter count.

\textit{Input structure.} The sparse inputs of \vtwo{} help with every function class, saving 0.33 to 0.38 experts with KAN curves, 0.61 to 0.85 with MLP curves and 0.50 to 0.65 with linear curves, while using 64 times fewer parameters than the dense KAN. The same holds on Gemma~4, where \vtwo{} needs 0.30 to 0.67 fewer experts than \vone{} at matched test perplexity (Table~\ref{tab:a100}(a)).

The two design choices therefore complement each other. The input structure provides the larger share of the gain, and the KAN adds to it in every setting: it gives the best router for both input structures, it makes the unstructured dense inputs competitive where an MLP of the same size is not, and its curves can be read directly, which shows that \vone{} learns the same own-score rule as \vtwo{} and only approximates the share (Section~\ref{sec:interp}). \vtwo{} combines the best inputs with the best function class in 123k parameters. The MLP and linear variants reuse the optimizer settings tuned for the KAN, so part of their gap on dense inputs may reflect tuning.

\textit{Fine-tuning the native router.} A natural alternative to adding a layer is to retrain the router itself for top-$p$. We fine-tune Qwen3's native router, starting from an exact copy, so that it both selects and mixes the experts with its own probabilities, on the same data and with the same objective as KANRoute. It falls short of both KANRoute routers (Table~\ref{tab:ablation}): \vtwo{} needs 0.52 to 0.91 fewer experts than the fine-tuned router and \vone{} 0.19 to 0.56 fewer, while the fine-tuned router improves on native skipping by only 0.08 to 0.18 experts. A linear function of the hidden state, even with about 100 times more trainable parameters than \vtwo{}, therefore does not match the nonlinear score correction that KANRoute learns. This run uses a single learning rate ($10^{-4}$) and seed without a search, so it shows that this fine-tuning setup falls short, not that no setting could do better.

\begin{table}[t]
\caption{Ablation on Qwen3-30B-A3B: input structure and function class of the correction, and fine-tuning the native router instead. Experts per token ($\downarrow$) at matched test perplexity, interpolated from each method's sweep.}
\label{tab:ablation}
\footnotesize
\centering
\begin{tabular*}{\textwidth}{@{\extracolsep{\fill}}llrccccc@{}}
\toprule
Inputs & Function & Params & +1\% & +2\% & +3\% & +4\% & +5\% \\
\midrule
\multirow{3}{*}{\shortstack[l]{All $E$ scores\\(\vone)}} & KAN & 7.86M & \textbf{7.55} & \textbf{7.19} & \textbf{6.91} & \textbf{6.70} & \textbf{6.50} \\
 & MLP & 7.86M & 7.94 & 7.61 & 7.40 & 7.23 & 7.12 \\
 & Linear & 0.79M & 7.78 & 7.45 & 7.22 & 7.04 & 6.85 \\
\midrule
\multirow{3}{*}{\shortstack[l]{Own score\\+ share (\vtwo)}} & KAN & 123k & \textbf{7.22} & \textbf{6.81} & \textbf{6.57} & \textbf{6.36} & \textbf{6.15} \\
 & MLP & 123k & 7.33 & 6.95 & 6.71 & 6.46 & 6.27 \\
 & Linear & 123k & 7.28 & 6.85 & 6.62 & 6.41 & 6.20 \\
\midrule
\shortstack[l]{Hidden state\\(native router)} & Fine-tuned & 12.6M & 7.74 & 7.55 & 7.37 & 7.22 & 7.06 \\
\midrule
\multicolumn{2}{@{}l}{Native skipping} & -- & 7.82 & 7.67 & 7.52 & 7.38 & 7.24 \\
\bottomrule
\end{tabular*}
\end{table}

\begin{figure}[t]
\centering
\includegraphics[width=0.8\textwidth]{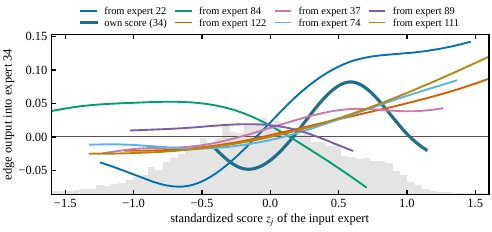}
\caption{Learned functions of \vone{} on Qwen3-30B-A3B, layer 24: the eight most important edges into expert 34, as functions of the input expert's standardized score $z_j$. The own-score edge is drawn thick, and each curve covers the range its input takes; grey shows where these inputs fall on 8,192 WikiText-103 test tokens.}
\label{fig:v1curves}
\end{figure}

\begin{figure*}[t]
\centering
\includegraphics[width=\textwidth]{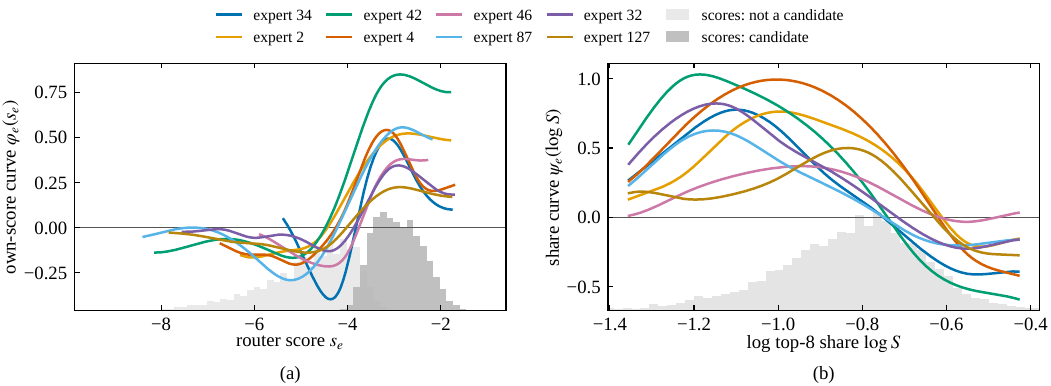}
\caption{Learned functions of \vtwo{} on Qwen3-30B-A3B, layer 24, for the eight most frequently selected experts. Top: own-score curves $\varphi_e$. Bottom: share curves $\psi_e$ over the log top-8 share of the native router; grey shows the input distribution.}
\label{fig:curves}
\end{figure*}

\subsubsection{Interpretability: What the KAN Routers Learned}
\label{sec:interp}
Because every KAN edge is a one-dimensional function, the trained routers can be inspected directly. We define an edge's importance as its mean absolute output on the tokens for which its target expert is a native top-$k$ candidate, since only those corrections can change the selection. Figs.~\ref{fig:v1curves} and~\ref{fig:curves} show the learned functions at layer 24 of Qwen3, evaluated over the router scores observed on 8,192 WikiText-103 test tokens.

\textit{\vone.} Fig.~\ref{fig:v1curves} shows the eight most important edges into expert 34, the expert whose correction carries the most importance at this layer (it is a native candidate for 85\% of tokens). Its own-score edge has the shape that \vtwo{} learns for its own-score curves: it lowers expert 34 just below its selection boundary ($z \approx 0.25$), raises it just above, and damps it again for the highest scores. For the eight experts of Fig.~\ref{fig:curves}, the own-score edges of the two routers are nearly the same function of the score (correlation 0.89 to 0.99 for seven experts, 0.52 for the eighth), but those of \vone{} are 6 to 60 times smaller. Own-score edges carry only 2.6\% of the importance of \vone{} at this layer (median 2.8\% over layers). The rest is spread over cross-expert edges: 90\% of the importance needs 5,180 of the 16,384 edges (median 5,145 over layers), and of the 128 strongest cross-expert edges, 63\% rise and 37\% fall over the range of their inputs. Each edge can be read on its own, but no small set of them explains the router's decisions.

The two routers therefore converge on the same own-score rule and differ in what they add to it. \vtwo{} makes this rule a main term and replaces the 16,256 cross-expert edges with a single explicit input, the top-$k$ share, which \vone{} can only approximate: a per-expert linear function of the log top-8 share explains a median of 78\% of the variance of the cross-expert part of \vone{} across layers (61\% to 97\%), but mostly through per-expert offsets; after removing each expert's mean, it explains a median of 23\%. With 64 times fewer parameters, \vtwo{} needs 0.33 to 0.38 fewer experts per token at matched test perplexity, has a smaller MMLU cost than \vone{} (Table~\ref{tab:acc}), and its whole behavior can be read from two curves per expert.

Fig.~\ref{fig:curves} shows the learned functions of \vtwo{} on Qwen3. The own-score curves are small for low scores and rise steeply to a peak near the scores at which experts are typically selected, sharpening the distinction near the stopping point and mildly damping dominant experts. The share curves add a positive group boost when the native top-8 hold little probability and a negative one when they hold much. The positive boost lets the candidates' combined selection probability reach the threshold sooner, so top-$p$ can stop early in exactly the case where native top-$p$ cannot.

\section{Conclusion}
KANRoute retrofits a frozen MoE model with a small KAN layer that corrects the router's scores, so that top-$p$ routing adapts the number of experts per token while the experts that run keep their original weights, and a single threshold sets the quality-computation trade-off at inference time. Across five models, \vtwo{} runs the fewest experts of all methods at every quality budget. On Qwen3-30B-A3B, Gemma-4-26B-A4B and ERNIE-4.5-21B-A3B, it removes up to 23\%, 36\% and 50\% of the experts for a 5\% perplexity increase and saves up to 13.6\%, 19.6\% and 32.0\% of the decoding energy per token. On a Jetson AGX Orin, at about a 2\% perplexity increase, it saves 12.0\% and 11.3\% of the energy per token on Qwen1.5-MoE-A2.7B and OLMoE-1B-7B at batch size 1, and 23.1\% and 13.4\% at batch size 8, and its small router shortens the decode step rather than lengthening it. At Ada-K's own operating point on Qwen3, it runs fewer experts than Ada-K while matching it on MMLU and outperforming it on the zero-shot tasks and GSM8K. These results come from a router of about 123k parameters, transferred across four model families without retuning. Our ablation shows that the router's input structure and the KAN complement each other: the inputs provide the larger share of the gain, and the KAN gives the best router for every input structure while keeping its learned rule readable. Future work will report results over multiple seeds, compare against Ada-K across several operating points, measure downstream accuracy on Gemma~4, and quantify the remaining headroom against an oracle expert selection.

\bibliographystyle{ACM-Reference-Format}
\bibliography{references}

\end{document}